\documentclass{article}

\PassOptionsToPackage{numbers, compress}{natbib}

\usepackage[sglblindworkshop, final]{neurips_2026}
\workshoptitle{E-values: From Statistics To ML}

\usepackage[utf8]{inputenc} 
\usepackage[T1]{fontenc}    
\usepackage{hyperref}       
\usepackage{url}            
\usepackage{booktabs}       
\usepackage{amsfonts}       
\usepackage{amsmath}
\usepackage{graphicx}
\usepackage{nicefrac}       
\usepackage{microtype}      
\usepackage{xcolor}         
\newcommand{\E}{\mathbb E}

\usepackage{tabularx}

\usepackage{amsthm}
\newtheorem{theorem}{Theorem}
\newtheorem{proposition}[theorem]{Proposition}

\title{Anytime-Valid LLM Evaluation with Cost-Aware Adaptive Generation Depth}

\author{%
  Tatiana Bielakova \\
  ETH Zurich \\
  \texttt{tatiana.bielakova@gmail.com} \\
}

\begin{document}

\maketitle
\begin{abstract}
Evaluating an LLM often involves sampling multiple responses to the same task.
Because generations from the same task tend to be clustered, they should not be
treated as independent experimental units. More generations reduce uncertainty within tasks, while more tasks provide information across tasks. We study this breadth--depth trade-off in sequential paired
model comparison using a bounded task-level aGRAPA e-process with generation
depth selected predictably from completed tasks. We relate the classical
cost-optimal allocation rule to local e-value growth and derive an effect-aware
depth under the quadratic aGRAPA approximation. Across the cost scenarios, the data-driven policies averaged over the six discovery-selected HumanEval comparisons differed from the validation-best fixed depths by at most \(1.1\) percentage points in rejection probability and \(1.5\) percentage points of budget in restricted decision cost.
\end{abstract}

\section{Introduction}

How many generations should an LLM evaluation collect for each task? Repetition
reduces within-task uncertainty, but generations from the same task share its
difficulty and therefore provide different information from new tasks. Under a
fixed budget, the appropriate balance depends on the relative costs and the
variation within and between tasks.

We study this breadth--depth trade-off in sequential bounded paired model
comparison, treating tasks as clusters and generations as observations within
them. Before observing each task, our procedure selects a generation depth,
averages the resulting paired outcomes, and makes one bounded aGRAPA update.
Because the depth and betting fraction depend only on completed tasks, the
process remains anytime valid. Thus, the task-level e-process
provides validity, while depth selection affects efficiency.

We connect classical cost-optimal allocation to local expected log-growth per
unit cost and derive an effect-aware depth under the quadratic aGRAPA
approximation. The rules are similar for weak signals but can differ for strong
signals. On HumanEval, they make similar choices, and fixing the general depth
after a 25-task pilot performs nearly as well as continuous adaptation.

\section{Related Work}

Repeated generations can improve estimates of LLM performance
\citep{zhang_beyond_2026}, but scores remain clustered by task because prompts
differ in difficulty. However, several studies have demonstrated substantial within-prompt dependence under repeat prompting, with intracluster correlation in the range 0.3--0.7 \citep{mustahsan_stochasticity_2025, gallo_establishing_2025, miller_adding_2024}. The resulting allocation problem is closely
related to cluster sampling and experimental design. In the literature, the
optimal number of observations per cluster depends on the intraclass
correlation and the relative costs of opening and sampling a cluster
\citep{Cochran1953Sampling, raudenbush_statistical_1997}. These results usually concern
fixed-horizon estimation.

Sequential inference based on e-values and e-processes supports continuous monitoring while retaining
anytime validity \citep{ramdas2023gametheoretic, grunwald2024safe}. For
bounded outcomes, aGRAPA chooses betting fractions using past observations
\citep{waudbysmith2024betting}, and sequential methods have recently been
applied to adaptive LLM evaluation \citep{arviv_stop_2026,hsu_efficient_2026}. We connect
these methods to the breadth--depth allocation problem by
making one valid update per task and selecting the within-task
generation depth based on aGRAPA evidence growth.

\section{Methodology}

The task-level e-process determines validity, whereas the
choice of generation depth determines efficiency. Any depth chosen predictably
from completed tasks may therefore be used in the process below.

\subsection{Setting}

Let \(g=1,2,\ldots\) denote independent evaluation tasks sampled from a target
population. For task \(g\), define the paired score difference
\(X_{gi}=S^A_{gi}-S^B_{gi}\in[-1,1]\) on repetition \(i\). Conditional on the task,
the repeated differences are i.i.d.\ with mean \(\theta_g\). We test
\[
H_0:\Delta\leq\Delta_0
\qquad\text{against}\qquad
H_1:\Delta>\Delta_0,
\qquad
\Delta=\mathbb{E}[\theta_g].
\]
At depth \(J\), let \(Y_g(J)=J^{-1}\sum_{i=1}^JX_{gi}\). Its variance satisfies
\begin{equation}
\label{eq:cluster_variance}
v(J):=\operatorname{Var}\{Y_g(J)\}
=\tau^2+\frac{\sigma^2}{J},
\end{equation}
where \(\tau^2=\operatorname{Var}(\theta_g)\) is the between-task variance and
\(\sigma^2=\mathbb{E}[\operatorname{Var}(X_{gi}\mid g)]\) is the within-task variance. Because tasks are independent and \(J_g\) is selected before
task \(g\) is observed, \(\mathbb E[Y_g(J_g)\mid\mathcal F_{g-1}]=\Delta\). This conditional-mean property establishes validity.

\subsection{Cluster-level aGRAPA}

Repeated rollouts from the same task are not treated as independent
experimental units. Before observing task \(g\), we use completed tasks to
select a predictable depth \(J_g\), compute \(Y_g(J_g)\), and make one bounded
aGRAPA update \citep{waudbysmith2024betting}:
\begin{equation}
\label{eq:cluster_agrapa}
E_G
=
\prod_{g=1}^G
\left\{
1+\lambda_g\bigl(Y_g(J_g)-\Delta_0\bigr)
\right\}.
\end{equation}
Writing
\(\widehat\delta_{g-1,+}
=\max(\widehat\Delta_{g-1}-\Delta_0,0)\), the betting parameter is
\begin{equation}
\lambda_g
=
\operatorname{clip}_{[0,\,(1-\varepsilon)/(1+\Delta_0)]}
\left\{
\frac{\widehat\delta_{g-1,+}}
{\widehat\tau_{g-1}^{\,2}
+\widehat\sigma_{g-1}^{\,2}/J_g
+\widehat\delta_{g-1,+}^{\,2}
+\gamma_g}
\right\},
\end{equation}
where \(\gamma_g>0\) is a vanishing regularizer.

Because \(J_g\) and \(\lambda_g\) use only completed tasks, they are predictable.
Since \(Y_g(J_g)\in[-1,1]\), clipping keeps each factor nonnegative.
Moreover, under \(H_0\),
\(\mathbb E[Y_g(J_g)-\Delta_0\mid\mathcal F_{g-1}]\leq0\).
Thus, \((E_G)\) is a test supermartingale, and Ville's inequality permits
rejection when \(E_G\geq1/\alpha\).

\subsection{Evidence-efficient generation depth}

Suppose that opening a task costs $c_0$ and each rollout costs $c_1$, giving the total cost
$C(J)=c_0+c_1J$. The following proposition connects the classical depth--breadth allocation to sequential evidence accumulation.

\begin{proposition}[Evidence-efficient depth]
\label{prop:depth}
Under the continuous-budget approximation and
\eqref{eq:cluster_variance}, the depth minimizing variance under a fixed
budget is
\begin{equation}
\label{eq:jgeneral}
J_{\mathrm{general}}^\ast
=
\sqrt{\frac{c_0}{c_1}\frac{\sigma^2}{\tau^2}}
=
\sqrt{\frac{c_0}{c_1}\frac{1-\rho}{\rho}},
\end{equation}
where \(\rho=\tau^2/(\tau^2+\sigma^2)\).
This rule also maximizes local log-growth per unit cost for any \(e\)-process
satisfying \(r_J(\delta)=\kappa\delta^2/v(J)+o(\delta^2)\), with
\(\delta=\Delta-\Delta_0\to0^+\), where \(\kappa>0\) does not depend on \(J\).
Under the quadratic aGRAPA approximation
\(r_J(\delta)\approx\delta^2/[2\{v(J)+\delta^2\}]\), and provided that the
unconstrained bet is admissible, the corresponding effect-aware depth is
\begin{equation}
\label{eq:jeffect}
J_{\mathrm{EA}}^\ast
=
\sqrt{\frac{c_0}{c_1}
\frac{\sigma^2}{\tau^2+\delta^2}}
=
J_{\mathrm{general}}^\ast
\sqrt{\frac{\tau^2}{\tau^2+\delta^2}}.
\end{equation}
\end{proposition}

The rules satisfy
\begin{equation}
\frac{J_{\mathrm{general}}^\ast}{J_{\mathrm{EA}}^\ast}
=
\sqrt{1+\left(\frac{\delta}{\tau}\right)^2}.
\end{equation}
The rules are similar near the null. Larger model differences favour evaluating more tasks, while greater within-task variation or task-opening costs favour more generations per task.

Writing \(q(J)=r_J(\delta)/C(J)\), under the quadratic approximation,
\[
1-\frac{q(J_{\mathrm{general}}^\ast)}
        {q(J_{\mathrm{EA}}^\ast)}
\leq
\left(
\frac{\sqrt{1+(\delta/\tau)^2}-1}
     {\sqrt{1+(\delta/\tau)^2}+1}
\right)^2
=
O\!\left\{(\delta/\tau)^4\right\}.
\]
Thus, near the null, the general rule loses little evidence efficiency and
does not require estimating the effect. In practice, we use estimates from
completed tasks and restrict the resulting depth to the admissible integer
grid. Proofs and implementation
details are given in Appendices~\ref{app:proofs}
and~\ref{app:depth-implementation}.

\section{Experiments}

\subsection{Controlled simulations}

\begin{figure}[h]
\centering
\includegraphics[width=\linewidth]{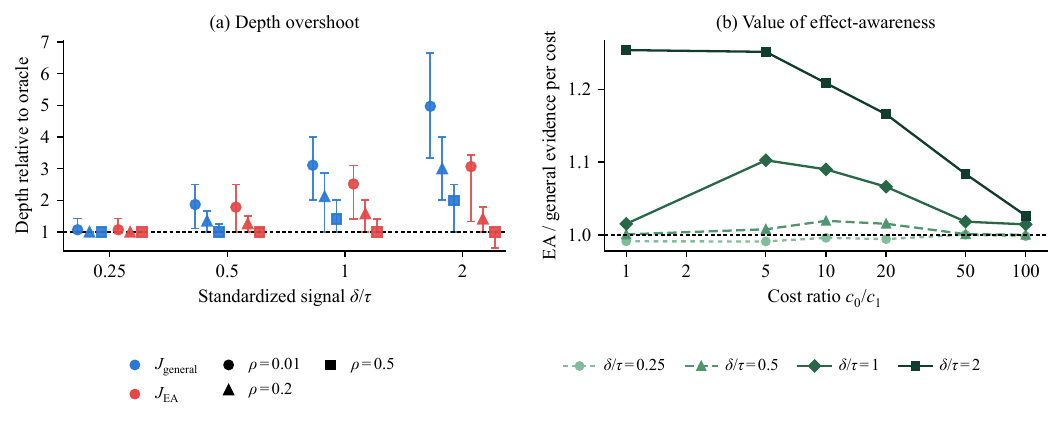}
\caption{\textbf{Allocation rules under controlled sampling.}
Panel (a) compares the population-prescribed general and quadratic
effect-aware depths with the numerically optimized discrete reference over
\(J\in\{1,\ldots,40\}\). The points show the spread across the simulated
correlation and cost-ratio settings at each standardized signal. Panel (b) shows
the median ratio of adaptive effect-aware to general evidence per cost across
the twelve \((\rho,W)\) settings. Values above one favour effect awareness.}
\label{fig:main}
\end{figure}

We simulate \(V=0.22\),
\(\rho\in\{0.01,0.2,0.5\}\),
\(\delta/\tau\in\{0,0.25,0.5,1,2\}\),
\(c_0/c_1\in\{1,5,10,20,50,100\}\), and
\(W\in\{5,10,25,50\}\), using 2,000 validation repetitions per configuration.
Effects are chosen separately for each \(\rho\) to preserve the standardized
signal grid. Across the simulated null configurations, the largest observed
rejection probability among the four data-driven policies was \(3.15\%\),
below the nominal \(5\%\) level. The rules have similar median evidence efficiency when
\(\delta/\tau\leq0.5\). At \(\delta/\tau=2\), the median effect-aware-to-general
evidence ratio decreases from \(1.25\) at \(c_0/c_1=1\) to \(1.03\) at
\(c_0/c_1=100\) (see Figure~\ref{fig:main}). Effect awareness is therefore most useful when the signal is
large and opening new tasks is relatively inexpensive.

\subsection{HumanEval application}

We use HumanEval \citep{chen2021evaluating_humaneval}, comprising 164 coding
tasks, to compare the base and Python variants of CodeLlama-7B, 13B, and 34B.
For each task and model, 50 recorded generations are available, sampled at
temperature \(0.2\) using top-\(p\) sampling with \(p=0.95\) and we use 40 after
randomly reordering them within each task. We consider eight one-sided
comparisons under matched budgets and
\(c_0/c_1\in\{1,5,10,20,50,100\}\), where these ratios are design scenarios rather than measured HumanEval costs. Using 200 discovery orderings, we retain six comparisons for which at least one evaluated fixed depth had positive mean full-horizon log-evidence per cost at every cost ratio.
Results use 1,000 separate validation orderings with \(c_0/c_1\in\{10,50\}\) in Table~\ref{tab:humaneval_performance}, with the remaining comparisons reported in the appendix~\ref{app:experiments}.

The first 25 tasks are sampled at \(J=10\) and contribute to both estimation
and the e-process. The pilot-fixed policies then hold the estimated depth
constant, while the adaptive policies update it after each task.
For the retained comparisons,
\(\widehat\rho\in[0.41,0.51]\) and
\(\widehat\delta/\widehat\tau\in[0.18,0.36]\), giving a quadratic
efficiency-loss bound below \(0.1\%\).

The pilot therefore measures online recovery
of $J^\star$ rather than the separation between the rules. At \(c_0/c_1=10\), the strongest displayed fixed choice is \(J=5\), compared
with \(J=10\) at \(c_0/c_1=50\). All four data-driven policies remain within
approximately one percentage point of the best evaluated fixed-depth reference,
whereas poorly chosen fixed depths reduce rejection and increase decision cost.

\begin{table}[h]
\centering
\small
\setlength{\tabcolsep}{4pt}
\renewcommand{\arraystretch}{1.12}
\caption{\textbf{HumanEval performance under matched budgets.}
Entries are paired differences from the metric-specific validation-best fixed
depth over \(J\in\{1,\ldots,20,30,40\}\), with standard errors across six
comparisons. Reference rejection and restricted decision cost were \(93.6\%\)
and \(33.8\%\) at \(c_0/c_1=10\), and \(77.2\%\) and \(53.3\%\) at
\(c_0/c_1=50\). Non-rejections receive the full budget. The reference is
descriptive rather than deployable; negative values indicate improvement and
bold entries identify the best displayed fixed depth.}
\label{tab:humaneval_performance}
\begin{tabular}{l cc cc}
\toprule
& \multicolumn{2}{c}{$c_0/c_1=10$}
& \multicolumn{2}{c}{$c_0/c_1=50$} \\
\cmidrule(lr){2-3}\cmidrule(lr){4-5}
Policy
& \shortstack{Rejection\\shortfall (pp)}
& \shortstack{Excess decision cost\\(pp of budget)}
& \shortstack{Rejection\\shortfall (pp)}
& \shortstack{Excess decision cost\\(pp of budget)} \\
\midrule
Fixed $J=1$
& $7.58$ {\scriptsize $(2.95)$}
& $11.40$ {\scriptsize $(1.12)$}
& $26.70$ {\scriptsize $(3.19)$}
& $20.18$ {\scriptsize $(2.46)$} \\
Fixed $J=5$
& $\mathbf{0.20}$ {\scriptsize $(0.11)$}
& $\mathbf{0.20}$ {\scriptsize $(0.08)$}
& $2.47$ {\scriptsize $(0.53)$}
& $1.44$ {\scriptsize $(0.38)$} \\
Fixed $J=10$
& $3.07$ {\scriptsize $(1.10)$}
& $4.66$ {\scriptsize $(0.56)$}
& $\mathbf{0.13}$ {\scriptsize $(0.10)$}
& $\mathbf{0.13}$ {\scriptsize $(0.06)$} \\
Fixed $J=20$
& $11.42$ {\scriptsize $(3.73)$}
& $14.70$ {\scriptsize $(1.31)$}
& $3.13$ {\scriptsize $(0.67)$}
& $2.97$ {\scriptsize $(0.13)$} \\
Fixed $J=40$
& $26.45$ {\scriptsize $(6.26)$}
& $29.32$ {\scriptsize $(1.68)$}
& $10.92$ {\scriptsize $(1.89)$}
& $9.89$ {\scriptsize $(0.60)$} \\
\midrule
Adaptive $J_{\mathrm{general}}$
& $-0.70$ {\scriptsize $(0.28)$}
& $-0.18$ {\scriptsize $(0.41)$}
& $0.43$ {\scriptsize $(0.27)$}
& $0.04$ {\scriptsize $(0.08)$} \\
Pilot-fixed $J_{\mathrm{general}}$
& $-0.40$ {\scriptsize $(0.33)$}
& $0.15$ {\scriptsize $(0.37)$}
& $0.58$ {\scriptsize $(0.18)$}
& $0.09$ {\scriptsize $(0.13)$} \\
Adaptive $J_{\mathrm{EA}}$
& $-0.77$ {\scriptsize $(0.35)$}
& $-0.19$ {\scriptsize $(0.43)$}
& $0.43$ {\scriptsize $(0.34)$}
& $-0.03$ {\scriptsize $(0.10)$} \\
Pilot-fixed $J_{\mathrm{EA}}$
& $-0.47$ {\scriptsize $(0.33)$}
& $0.22$ {\scriptsize $(0.35)$}
& $0.55$ {\scriptsize $(0.22)$}
& $0.12$ {\scriptsize $(0.13)$} \\
\bottomrule
\end{tabular}
\end{table}

\section{Discussion and conclusion}

Repeated generations share task-specific variation and are not independent
units. The task-level e-process preserves anytime validity while generation
depth is chosen predictably from completed tasks. The general rule is locally
evidence-efficient; effect awareness can improve evidence per cost when model
separation is large.

On HumanEval, both rules perform similarly, and a 25-task pilot is nearly as
effective as continuous adaptation. Together, the loss bound and empirical
results support the general rule as a default, with effect awareness becoming
relevant when model separation is large relative to between-task variation.

The study is limited to one benchmark and hypothetical cost ratios. The method
also assumes independent tasks from a target population and exchangeable
generations within tasks. Future work should measure deployment costs, examine
broader task and model populations, and extend the method to nonexchangeable
generations or task drift.

\clearpage
\small
\bibliographystyle{abbrvnat}

\appendix

\normalsize
\normalsize

\newpage

\section{Proofs}
\label{app:proofs}

\subsection{Proof of Proposition~\ref{prop:depth}}
\begin{proof}[Proof of Proposition~\ref{prop:depth}]
Let
\[
C(J)=c_0+c_1J,
\qquad
v(J)=\tau^2+\frac{\sigma^2}{J}.
\]
A budget \(B\) permits approximately \(B/C(J)\) tasks. The variance of the
resulting estimator is proportional to
\[
C(J)v(J)
=
(c_0+c_1J)
\left(\tau^2+\frac{\sigma^2}{J}\right).
\]
Differentiating gives
\[
\frac{\mathrm d}{\mathrm dJ}\{C(J)v(J)\}
=
c_1\tau^2-\frac{c_0\sigma^2}{J^2}.
\]
Since the second derivative is positive, the unique continuous minimizer is
\[
J_{\mathrm{general}}^\ast
=
\sqrt{\frac{c_0}{c_1}\frac{\sigma^2}{\tau^2}}.
\]

For the effect-aware rule,
\[
\E[Y_g(J)-\Delta_0]=\delta,
\qquad
\E[\{Y_g(J)-\Delta_0\}^2]=v(J)+\delta^2.
\]
The quadratic approximation to the expected one-task aGRAPA log-growth is
\[
r_J(\lambda)
\approx
\lambda\delta
-\frac{\lambda^2}{2}\{v(J)+\delta^2\}.
\]
Its maximizer is
\[
\lambda_J^\ast
=
\frac{\delta}{v(J)+\delta^2},
\qquad
r_J^\ast
\approx
\frac{\delta^2}{2\{v(J)+\delta^2\}}.
\]
Maximizing \(B r_J^\ast/C(J)\) is therefore equivalent to minimizing
\[
C(J)\{v(J)+\delta^2\}.
\]
Differentiation gives
\[
\frac{\mathrm d}{\mathrm dJ}
\left[
C(J)\{v(J)+\delta^2\}
\right]
=
c_1(\tau^2+\delta^2)
-\frac{c_0\sigma^2}{J^2}.
\]
The second derivative is positive, so
\[
J_{\mathrm{EA}}^\ast
=
\sqrt{\frac{c_0}{c_1}
      \frac{\sigma^2}{\tau^2+\delta^2}}
=
J_{\mathrm{general}}^\ast
\sqrt{\frac{\tau^2}{\tau^2+\delta^2}}.
\]
\end{proof}

\subsection{Loss from using the general depth}
\label{app:loss-bound}

Under the quadratic approximation, define
\[
F(J)
=
C(J)\{v(J)+\delta^2\},
\]
so that optimized expected log-growth per unit cost is proportional to
\(1/F(J)\). Let
\[
s=\frac{\delta}{\tau},
\qquad
d=\sqrt{1+s^2},
\qquad
u=\sqrt{\frac{c_1}{c_0}}\frac{\sigma}{\tau}.
\]
Substitution of the two depths gives
\[
F(J_{\mathrm{EA}}^\ast)
=
c_0\tau^2(d+u)^2,
\qquad
F(J_{\mathrm{general}}^\ast)
=
c_0\tau^2(1+u)(d^2+u).
\]
Their absolute difference is
\[
F(J_{\mathrm{general}}^\ast)-F(J_{\mathrm{EA}}^\ast)
=
\sqrt{c_0c_1}\,\sigma
\frac{\left(\sqrt{\tau^2+\delta^2}-\tau\right)^2}{\tau}.
\]

The relative loss in quadratic evidence efficiency is therefore
\[
L
=
1-
\frac{q(J_{\mathrm{general}}^\ast)}
     {q(J_{\mathrm{EA}}^\ast)}
=
\frac{u(d-1)^2}{(1+u)(d^2+u)}.
\]
The right-hand side is maximized over \(u>0\) at \(u=d\), yielding
\[
L
\leq
\left(\frac{d-1}{d+1}\right)^2
=
\left(
\frac{\sqrt{1+s^2}-1}
     {\sqrt{1+s^2}+1}
\right)^2
=
\frac{s^4}{16}+O(s^6).
\]

\subsection{Validity under predictable depth}
\begin{proposition}[Validity under predictable depth]
\label{prop:predictable_depth}
Suppose \(Y_g(J)\in[-1,1]\) and, under \(H_0\),
\[
\E\!\left[Y_g(J)\mid\mathcal F_{g-1}\right]\leq\Delta_0
\]
for every admissible depth \(J\)\ in a finite set
\(\mathcal J\). Let \(J_g\) and \(\lambda_g\) be
\(\mathcal F_{g-1}\)-measurable, with
\[
0\leq\lambda_g
\leq
\frac{1-\varepsilon}{1+\Delta_0},
\qquad \varepsilon\in(0,1).
\]
Then, with \(E_0=1\),
\[
E_G
=
\prod_{g=1}^G
\left\{
1+\lambda_g\bigl(Y_g(J_g)-\Delta_0\bigr)
\right\}
\]
is a nonnegative test supermartingale. Consequently,
\[
\Pr_{H_0}\!\left(
\sup_{G\geq1}E_G\geq\frac1\alpha
\right)
\leq\alpha.
\]
\end{proposition}
\begin{proof}
Because \(Y_g(J_g)\geq-1\),
\[
1+\lambda_g\{Y_g(J_g)-\Delta_0\}
\geq
1-\lambda_g(1+\Delta_0)
\geq\varepsilon,
\]
so every multiplicative factor is positive.
Because \(J_g\) is \(\mathcal F_{g-1}\)-measurable and takes
values in the finite set \(\mathcal J\),
\[
\E\!\left[Y_g(J_g)\mid\mathcal F_{g-1}\right]
=\sum_{J\in\mathcal J}
\mathbf 1\{J_g=J\}\,
\E\!\left[Y_g(J)\mid\mathcal F_{g-1}\right]
\leq\Delta_0 ,
\]
so that, \(\lambda_g\) being nonnegative and
\(\mathcal F_{g-1}\)-measurable,
\[
\begin{aligned}
\E\!\left[E_g\mid\mathcal F_{g-1}\right]
&=
E_{g-1}
\left(
1+\lambda_g\bigl(
\E[Y_g(J_g)\mid\mathcal F_{g-1}]
-\Delta_0\bigr)
\right)\\
&\leq E_{g-1}.
\end{aligned}
\]
Thus, \((E_G)_{G\geq0}\) is a nonnegative test supermartingale. Ville's
inequality gives the stated time-uniform Type-I error bound.
\end{proof}

\section{Simulations}

\label{app:simulations}
\paragraph{Data-generating process.}
We use a bounded beta--Bernoulli model with total variance \(V=0.22\). For a
given mean difference \(\delta\) and intraclass correlation \(\rho\), define
\[
a=\sqrt{V+\delta^2},\qquad
m=\frac{1+\delta/a}{2},\qquad
k_\rho=\rho^{-1}-1.
\]
For each task, we generate
\[
p_g\sim\operatorname{Beta}(mk_\rho,(1-m)k_\rho),\qquad
B_{gi}\mid p_g\sim\operatorname{Bernoulli}(p_g),\qquad
X_{gi}=a(2B_{gi}-1).
\]
This gives
\[
\mathbb E[X_{gi}]=\delta,\qquad
\operatorname{Var}(X_{gi})=V,\qquad
\tau^2=\rho V,\qquad
\sigma^2=(1-\rho)V,
\]
while keeping \(X_{gi}\in[-1,1]\) over the studied parameter grid
(the largest value is \(a=0.81\), at \(\rho=0.5\) and
\(\delta/\tau=2\)).
\paragraph{Simulation design.}
Table~\ref{tab:simulation_design} summarizes the simulation settings. For each
standardized signal \(s=\delta/\tau\), the raw effect is set to
\(\delta=s\sqrt{\rho V}\). We normalize \(c_1=1\) and use the matched budget
\(B=200(c_0/c_1+10)\), equal to the cost of evaluating 200 tasks at depth 10.
The reference depth of 10 is the warm-up depth; the HumanEval
budgets in Section~\ref{app:experiments} instead use \(J_{\max}\) as reference
depth, so budgets are not comparable across the two studies.
\begin{table}[h]
\centering
\small
\setlength{\tabcolsep}{5pt}
\renewcommand{\arraystretch}{1.08}
\caption{Controlled simulation settings.}
\label{tab:simulation_design}
\begin{tabular}{ll}
\toprule
Quantity & Values \\
\midrule
Total variance \(V\) & \(0.22\) \\
Intraclass correlation \(\rho\) & \(0.01,\,0.2,\,0.5\) \\
Standardized signal \(\delta/\tau\) & \(0,\,0.25,\,0.5,\,1,\,2\) \\
Cost ratio \(c_0/c_1\) & \(1,\,5,\,10,\,20,\,50,\,100\) \\
Admissible depth \(J\) & \(1,\ldots,40\) \\
Warm-up length \(W\) & \(5,\,10,\,25,\,50\) \\
Warm-up depth & \(10\) \\
Regularizer & \(\gamma_g=0.05/\sqrt{n_{g-1}+1}\) \\
Clipping margin & \(\varepsilon=0.001\) \\
Rejection threshold & \(1/\alpha=20\) \\
Discovery repetitions & \(500\) per configuration \\
Validation repetitions & \(2{,}000\) per configuration \\
Random seed & \(2026\) \\
\bottomrule
\end{tabular}
\end{table}
We compare adaptive and pilot-fixed versions of
\(J_{\mathrm{general}}\) and \(J_{\mathrm{EA}}\). The pilot-fixed policies
estimate the depth after the warm-up and then hold it constant; the adaptive
policies update it after every completed task. The numerically optimized fixed
depth maximizes population expected log-evidence per cost over
\(J\in\{1,\ldots,40\}\) and is used only as a reference.
A second reference, the discovery-selected best fixed depth,
maximizes the same criterion on independent discovery repetitions.
We report rejection probability, full-horizon log-evidence per cost, selected
depth, and restricted decision cost. Non-rejecting trajectories are assigned
the full matched budget.
\begin{figure}[t]
\centering
\includegraphics[width=0.75\linewidth]{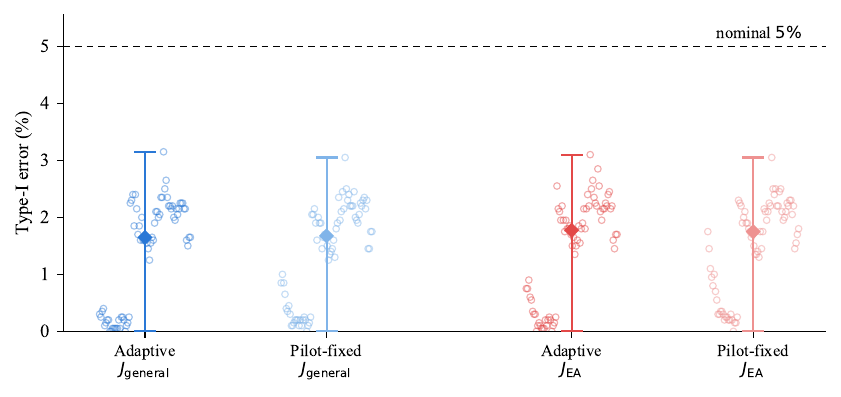}
\caption{\textbf{Null calibration of the four data-driven depth policies.}
Small points show rejection probabilities for the 72 null configurations per
policy: three correlations, six cost ratios, and four warm-up lengths.
Diamonds show medians and whiskers show the full range. Each configuration uses
2,000 repetitions, and the dashed line marks the nominal \(5\%\) level. The
largest observed rejection probability was \(3.15\%\), with a \(95\%\)
binomial Wilson interval of \([2.47\%,4.01\%]\), attained by
adaptive \(J_{\mathrm{general}}\) at \(\rho=0.5\), \(c_0/c_1=1\) and warm-up
length \(25\).}
\label{fig:simulation_null_calibration}
\end{figure}
All null configurations remain below the nominal level. The median rejection
probabilities across configurations range from \(1.65\%\) to \(1.78\%\), showing
that the four policies are conservative in this experiment.
The numerically optimized fixed depth, which uses no data, has a
median of \(1.92\%\) and a maximum of \(3.05\%\), so the residual level is a
property of the e-process rather than of selecting depth online.
Results under the
alternative are summarized in Figure~\ref{fig:main}; full cell-level results
are provided with the supplementary output.

\section{Experiments: additional results}
\label{app:experiments}

\paragraph{Code and data.}The complete implementation, reproduction scripts, and analysis-ready data are
available in an anonymous repository \url{https://anonymous.4open.science/r/project-DF44/}

\subsection{Parameter estimation}

Let \(n=g-1\) denote the number of completed tasks, with depths \(J_h\),
task averages
\[
Y_h=\frac{1}{J_h}\sum_{i=1}^{J_h}X_{hi},
\qquad
\widehat\Delta_n=\bar Y_n=\frac{1}{n}\sum_{h=1}^nY_h,
\qquad
\widehat\delta_n=\widehat\Delta_n-\Delta_0.
\]
We estimate the within-task variance by
\[
\widehat\sigma_n^2
=
\max\left\{
10^{-10},
\frac{
\sum_{h=1}^n\sum_{i=1}^{J_h}(X_{hi}-Y_h)^2
}{
\sum_{h=1}^n(J_h-1)
}
\right\},
\]
and the between-task variance by
\[
\widehat\tau_n^2
=
\max\left\{
10^{-10},
\frac{\sum_{h=1}^n(Y_h-\bar Y_n)^2}{n-1}
-
\widehat\sigma_n^2\frac{1}{n}
\sum_{h=1}^n\frac{1}{J_h}
\right\}.
\]
The corresponding intraclass correlation estimate is
\[
\widehat\rho_n
=
\frac{\widehat\tau_n^2}
{\widehat\tau_n^2+\widehat\sigma_n^2}.
\]
The lower bound \(10^{-10}\) is a numerical floor. These working estimates use
completed tasks only; misspecification can affect the selected depth but not
the validity of the e-process.

\subsection{Implementation of the depth rules}
\label{app:depth-implementation}

Before task \(g\), the population quantities in
Equations~\eqref{eq:jgeneral} and \eqref{eq:jeffect} are replaced by estimates
from completed tasks. Writing
\[
\widehat\delta_{g-1,+}
=
\max(\widehat\delta_{g-1},0),
\]
the plug-in depths are
\[
\widetilde J_{\mathrm{general},g}
=
\sqrt{
\frac{c_0}{c_1}
\frac{\widehat\sigma_{g-1}^{\,2}}
     {\widehat\tau_{g-1}^{\,2}}
},
\qquad
\widetilde J_{\mathrm{EA},g}
=
\sqrt{
\frac{c_0}{c_1}
\frac{\widehat\sigma_{g-1}^{\,2}}
     {\widehat\tau_{g-1}^{\,2}
      +\widehat\delta_{g-1,+}^{\,2}}
}.
\]
The selected depth is the better neighbouring integer under the corresponding
cost--variance objective, restricted to \(J\in\{1,\ldots,40\}\). Adaptive
policies recalculate it after every task. Pilot-fixed policies calculate it
once after the 25-task pilot and hold only the depth fixed; the estimates used
to select the betting fraction continue to update.

\begin{table}[h]
\centering
\small
\caption{HumanEval experimental settings under matched budgets.}
\label{tab:experimental_specification}
\begin{tabularx}{\linewidth}{@{}p{0.21\linewidth}X@{}}
\toprule
\textbf{Parameter} & \textbf{Setting} \\
\midrule
Data
& Eight comparisons, 164 tasks and \(J_{\max}=40\). \\

Test
& \(H_0:\Delta\leq0\) versus \(H_1:\Delta>0\), with one task-level
aGRAPA update per task and rejection at \(E_g\geq20\). \\

Cost and budget
& \(c_0/c_1\in\{1,5,10,20,50,100\}\), \(c_1=1\), and
\(B=164(c_0/c_1+40)\). \\

Warm-up
& 25 tasks at \(J=10\), included in both cost and the e-process. \\

Depth policies
& Adaptive and pilot-fixed versions of
\[
\arg\min_{J\in\{1,\ldots,40\}}
(c_0/c_1+J)
\left(\hat\tau^2+d^2+\frac{\hat\sigma^2}{J}\right),
\]
where \(d=0\) for \(J_{\mathrm{general}}\) and
\(d=\max(\hat\delta,0)\) for \(J_{\mathrm{EA}}\). \\

Fixed depths
& \(J\in\{1,\ldots,20,30,40\}\), evaluated using 200 discovery and
1,000 independent validation orderings. \\

Reference
& Metric-specific validation-best fixed depth, used as a descriptive,
non-deployable benchmark. \\

Sampling
& Tasks are sampled with replacement; rollout order is randomized.
Policies use matched randomization within each trajectory. \\
\bottomrule
\end{tabularx}
\end{table}

\subsection{HumanEval Bench}
\label{app:human}

\subsubsection{Hypotheses tested}

\begin{table}[!htbp]
\centering
\caption{One-sided model comparisons in the HumanEval analysis. For every
row, model \(A\) is tested against model \(B\) using
\(H_0:\Delta_{A,B}\leq 0\) versus \(H_1:\Delta_{A,B}>0\), where
\(\Delta_{A,B}\) denotes the population-average paired difference.}
\label{tab:humaneval_hypotheses}
\small
\renewcommand{\arraystretch}{1.12}
\begin{tabular}{@{}p{0.25\textwidth}p{0.31\textwidth}p{0.31\textwidth}@{}}
\toprule
\textbf{Comparison} & \textbf{Model \(A\)} & \textbf{Model \(B\)} \\
\midrule
Model scale, base
& CodeLlama-13B
& CodeLlama-7B \\
Model scale, base
& CodeLlama-34B
& CodeLlama-13B \\
\addlinespace[0.2em]
Model scale, Python
& CodeLlama-13B-Python
& CodeLlama-7B-Python \\
Model scale, Python
& CodeLlama-34B-Python
& CodeLlama-13B-Python \\
\addlinespace[0.2em]
Python specialization
& CodeLlama-7B-Python
& CodeLlama-7B \\
Python specialization
& CodeLlama-13B-Python
& CodeLlama-13B \\
Python specialization
& CodeLlama-34B-Python
& CodeLlama-34B \\
\addlinespace[0.2em]
Cross-family comparison
& CodeLlama-34B
& CodeLlama-13B-Python \\
\bottomrule
\end{tabular}
\end{table}

\begin{table}[p]
\centering
\small
\setlength{\tabcolsep}{4pt}
\renewcommand{\arraystretch}{1.12}
\caption{\textbf{HumanEval performance at the remaining cost ratios.}
The reference row reports the absolute performance of the best evaluated fixed
depth \(J\), selected separately for each model comparison and metric from
\(J\in\{1,\ldots,20,30,40\}\). All remaining entries are paired mean
differences from that reference, with standard errors across the six
discovery-eligible model comparisons in parentheses. Lower values are better;
negative differences indicate improvement over the fixed-depth reference.
Bold entries mark the best among the displayed prespecified fixed depths.}
\label{tab:humaneval_performance_remaining}
\begin{tabular}{l cc cc}
\toprule
& \multicolumn{2}{c}{$c_0/c_1=1$}
& \multicolumn{2}{c}{$c_0/c_1=5$} \\
\cmidrule(lr){2-3}\cmidrule(lr){4-5}
Policy
& \shortstack{Rejection\\shortfall (pp)}
& \shortstack{Excess decision cost\\(pp of budget)}
& \shortstack{Rejection\\shortfall (pp)}
& \shortstack{Excess decision cost\\(pp of budget)} \\
\midrule
Best evaluated fixed $J$ (level)
& 100.0 & 11.5
& 97.8 & 25.1 \\
\midrule
Fixed $J=1$
& $\mathbf{0.00}$ {\scriptsize $(0.00)$}
& $\mathbf{0.00}$ {\scriptsize $(0.00)$}
& $1.53$ {\scriptsize $(1.16)$}
& $5.97$ {\scriptsize $(1.15)$} \\
Fixed $J=5$
& $0.43$ {\scriptsize $(0.36)$}
& $6.35$ {\scriptsize $(1.40)$}
& $\mathbf{0.20}$ {\scriptsize $(0.11)$}
& $\mathbf{1.27}$ {\scriptsize $(0.25)$} \\
Fixed $J=10$
& $3.42$ {\scriptsize $(2.15)$}
& $16.53$ {\scriptsize $(3.28)$}
& $4.07$ {\scriptsize $(1.80)$}
& $8.30$ {\scriptsize $(1.29)$} \\
Fixed $J=20$
& $13.30$ {\scriptsize $(5.81)$}
& $32.22$ {\scriptsize $(4.83)$}
& $13.35$ {\scriptsize $(4.93)$}
& $21.21$ {\scriptsize $(2.35)$} \\
Fixed $J=40$
& $33.47$ {\scriptsize $(9.38)$}
& $51.57$ {\scriptsize $(4.65)$}
& $32.23$ {\scriptsize $(8.38)$}
& $38.23$ {\scriptsize $(2.46)$} \\
\midrule
Adaptive $J_{\mathrm{general}}$
& $0.02$ {\scriptsize $(0.02)$}
& $1.41$ {\scriptsize $(0.18)$}
& $-0.33$ {\scriptsize $(0.28)$}
& $-0.01$ {\scriptsize $(0.43)$} \\
Pilot-fixed $J_{\mathrm{general}}$
& $0.05$ {\scriptsize $(0.05)$}
& $1.50$ {\scriptsize $(0.18)$}
& $-0.32$ {\scriptsize $(0.24)$}
& $0.11$ {\scriptsize $(0.41)$} \\
Adaptive $J_{\mathrm{EA}}$
& $0.02$ {\scriptsize $(0.02)$}
& $1.36$ {\scriptsize $(0.21)$}
& $-0.38$ {\scriptsize $(0.32)$}
& $0.03$ {\scriptsize $(0.41)$} \\
Pilot-fixed $J_{\mathrm{EA}}$
& $0.02$ {\scriptsize $(0.02)$}
& $1.45$ {\scriptsize $(0.18)$}
& $-0.30$ {\scriptsize $(0.24)$}
& $0.12$ {\scriptsize $(0.42)$} \\
\midrule
\addlinespace[0.2em]
& \multicolumn{2}{c}{$c_0/c_1=20$}
& \multicolumn{2}{c}{$c_0/c_1=100$} \\
\cmidrule(lr){2-3}\cmidrule(lr){4-5}
Policy
& \shortstack{Rejection\\shortfall (pp)}
& \shortstack{Excess decision cost\\(pp of budget)}
& \shortstack{Rejection\\shortfall (pp)}
& \shortstack{Excess decision cost\\(pp of budget)} \\
\midrule
Best evaluated fixed $J$ (level)
& 86.1 & 43.5
& 71.7 & 58.9 \\
\midrule
Fixed $J=1$
& $15.57$ {\scriptsize $(3.78)$}
& $16.29$ {\scriptsize $(1.12)$}
& $30.52$ {\scriptsize $(2.59)$}
& $19.58$ {\scriptsize $(2.73)$} \\
Fixed $J=5$
& $\mathbf{0.33}$ {\scriptsize $(0.15)$}
& $\mathbf{0.28}$ {\scriptsize $(0.13)$}
& $4.27$ {\scriptsize $(0.81)$}
& $2.51$ {\scriptsize $(0.30)$} \\
Fixed $J=10$
& $1.25$ {\scriptsize $(0.47)$}
& $1.80$ {\scriptsize $(0.18)$}
& $\mathbf{0.53}$ {\scriptsize $(0.26)$}
& $\mathbf{0.22}$ {\scriptsize $(0.13)$} \\
Fixed $J=20$
& $6.80$ {\scriptsize $(1.90)$}
& $8.31$ {\scriptsize $(0.35)$}
& $1.27$ {\scriptsize $(0.40)$}
& $1.14$ {\scriptsize $(0.11)$} \\
Fixed $J=40$
& $20.40$ {\scriptsize $(4.35)$}
& $19.83$ {\scriptsize $(1.09)$}
& $5.68$ {\scriptsize $(1.04)$}
& $4.89$ {\scriptsize $(0.37)$} \\
\midrule
Adaptive $J_{\mathrm{general}}$
& $-0.83$ {\scriptsize $(0.37)$}
& $-0.40$ {\scriptsize $(0.38)$}
& $0.52$ {\scriptsize $(0.17)$}
& $0.29$ {\scriptsize $(0.12)$} \\
Pilot-fixed $J_{\mathrm{general}}$
& $-0.58$ {\scriptsize $(0.41)$}
& $-0.16$ {\scriptsize $(0.33)$}
& $1.02$ {\scriptsize $(0.18)$}
& $0.27$ {\scriptsize $(0.09)$} \\
Adaptive $J_{\mathrm{EA}}$
& $-0.82$ {\scriptsize $(0.32)$}
& $-0.48$ {\scriptsize $(0.40)$}
& $0.55$ {\scriptsize $(0.21)$}
& $0.27$ {\scriptsize $(0.18)$} \\
Pilot-fixed $J_{\mathrm{EA}}$
& $-0.62$ {\scriptsize $(0.42)$}
& $-0.20$ {\scriptsize $(0.38)$}
& $0.95$ {\scriptsize $(0.15)$}
& $0.39$ {\scriptsize $(0.13)$} \\
\bottomrule
\end{tabular}
\end{table}

At \(c_0/c_1=1\), generations and prompts cost the same and fixed \(J=1\)
is optimal for every comparison. The data-driven policies use approximately
\(1.4\)--\(1.5\) additional percentage points of budget because their first
25 tasks are sampled at depth 10. This cost falls quickly once opening a new
task becomes more expensive than drawing another generation.

\begin{figure}[h]
\centering
\includegraphics[width=0.99\linewidth]{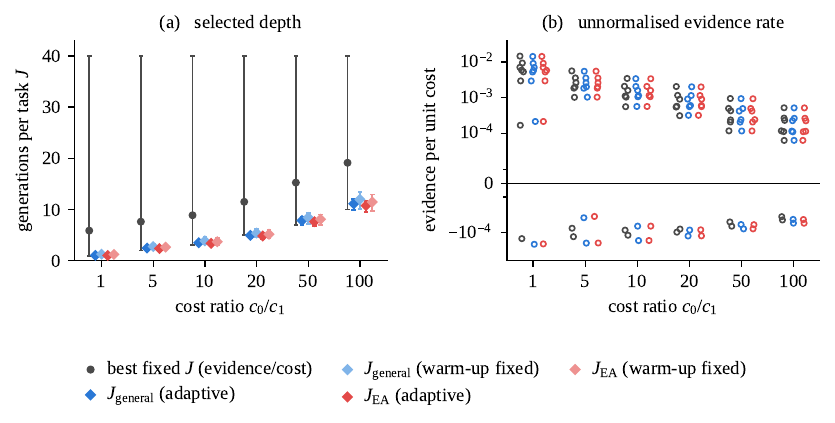}
\caption{\textbf{Selected depth and evidence accumulation for all eight
comparisons.} Left: generations per task selected by each policy across cost
ratios. Right: mean full-horizon log-evidence per unit cost, shown on a
symmetric logarithmic scale; the horizontal line marks zero. The two
comparisons excluded by the discovery criterion are shown alongside the six
retained comparisons.}
\label{fig:all8_appendix}
\end{figure}

\newpage


\end{document}